\documentclass{article}
\usepackage{booktabs}
\usepackage{amsfonts}
\usepackage{nicefrac}
\usepackage{microtype}
\usepackage{xcolor}
\usepackage{graphicx}
\usepackage{amsmath}
\usepackage{amssymb}
\usepackage{array}
\usepackage{multirow}
\usepackage{color}
\usepackage{colortbl}
\usepackage{framed}
\usepackage{bm}
\usepackage{xspace}
\usepackage{enumitem}
\usepackage{xparse}
\usepackage{algorithm}
\usepackage{listings}
\usepackage{url}
\usepackage{mathtools}
\usepackage{pifont}
\usepackage{mathtools}
\usepackage{lipsum}
\usepackage{adjustbox}
\usepackage{tcolorbox}
\tcbuselibrary{breakable,skins}  %
\usepackage{xcolor}
\usepackage{wrapfig}

\newcommand{\cmark}{\ding{51}}%
\newcommand{\xmark}{\ding{55}}%

\definecolor{Gray}{gray}{0.2}
\definecolor{lightgray}{gray}{0.92}
\definecolor{AmazonColor}{RGB}{246, 149, 1} %
\definecolor{OurColor}{RGB}{255, 182, 54}
\definecolor{OurColor}{RGB}{255, 223, 153} %

\definecolor{eu_gray}{RGB}{213, 217, 217} %
\definecolor{eu_gray}{RGB}{111, 115, 115}

\def \eg {\emph{e.g.}}
\def \etal {\emph{et al.}}

\definecolor{customgray}{gray}{0.35}

\newcommand{\tit}[1]{\smallbreak\noindent\textbf{#1.}}

\newcommand{\ours}{SPOT\xspace}
\newcommand{\dataset}{MIRROR dataset\xspace}

\newcommand{\TITLE}{\texttt{\small{Title}}\xspace}
\newcommand{\IMAGE}{\texttt{\small{Image}}\xspace}
\newcommand{\BULLET}{\texttt{\small{Features}}\xspace}
\newcommand{\DESCRIPTION}{\texttt{\small{Description}}\xspace}
\newcommand{\NOT}{\texttt{\small{Not Present}}\xspace}

\newcommand{\CONTR}{\texttt{\small{<CONTR>}}\xspace}
\newcommand{\CON}{\texttt{\small{Consistent}}\xspace}
\newcommand{\INCON}{\texttt{\small{Inconsistent}}\xspace}

\definecolor{pastelblue}{rgb}{0.85, 0.95, 0.98}
\definecolor{pastelpink}{rgb}{1.0,0.82,0.86}
\definecolor{pastelgreen}{rgb}{0.47,0.87,0.47}
\definecolor{pastelyellow}{rgb}{0.99,0.99,0.59}

\newtcolorbox{promptbox1}[1][]{
  enhanced,
  breakable,
  colback=pastelblue!20,
  colframe=pastelblue!20!black,
  leftrule=1.5mm,
  arc=1mm,
  boxrule=0.6pt,
  top=2mm, bottom=2mm, left=3mm, right=3mm,
  fonttitle=\bfseries,
  title=Prompt,
  fontupper=\ttfamily,
  #1,
  before upper={\color{black}},
}

\definecolor{backcolour}{rgb}{0.96,0.96,0.96}
\definecolor{GrayL}{gray}{0.3}
\definecolor{coolblack}{rgb}{0.0, 0.18, 0.39}
\definecolor{cornellred}{rgb}{0.7, 0.11, 0.11}
\definecolor{darktangerine}{rgb}{1.0, 0.66, 0.07}
\definecolor{deepcarrotorange}{rgb}{0.91, 0.41, 0.17}
\definecolor{noretcolor}{rgb}{0.847, 0.431, 0.8}
\definecolor{retcolor}{rgb}{0.627, 0.7686, 1.0}
\definecolor{relcolor}{RGB}{0, 176, 80}
\definecolor{imagecolor}{RGB}{254, 202, 203}
\definecolor{passagecolor}{RGB}{187, 232, 172}

\lstdefinestyle{mystyle}{
    backgroundcolor=\color{backcolour},   
    basicstyle=\ttfamily\footnotesize,
    breakatwhitespace=false,         
    breaklines=true,                 
    captionpos=b,                    
    keepspaces=true,                                 
    showspaces=false,                
    showstringspaces=false,
    showtabs=false,                  
    tabsize=2,
    escapeinside={(*}{*)},
}
\usepackage[preprint]{neurips_2026}

\usepackage[utf8]{inputenc} %
\usepackage[T1]{fontenc}    %
\usepackage{hyperref}       %
\usepackage{url}            %
\usepackage{booktabs}       %
\usepackage{amsfonts}       %
\usepackage{nicefrac}       %
\usepackage{microtype}      %
\usepackage{xcolor}         %

\title{SPOT: Spotting Product incOnsistencies Through Multimodal Representation Learning}

\author{%
  Federico Cocchi\thanks{Corresponding Author.} \\
  Amazon\\
  \texttt{fcocchi@amazon.com} \\
  \And
  Virginia Negri \\
  Amazon\\
  \texttt{vrgngr@amazon.com} \\
  \And
  Brayan Impata \\
  Amazon\\
  \texttt{biimpata@amazon.com} \\
}

\begin{document}

\maketitle

\begin{abstract}

Grounded multimodal systems presuppose that the evidence they consume is mutually supporting—that visual and textual elements describing the same entity agree. Verifying that this holds is a fundamental challenge in any domain where structured metadata accompanies visual content, from e-commerce product pages and digital publishing to medical imaging catalogs. We study the problem in e-commerce, where product images, titles, bullet points, and descriptions must remain mutually consistent at scale, and where downstream decisions are only as reliable as the evidence supporting them. We introduce \dataset, a benchmark of 14{,}000 training and 2{,}000 test samples with dual-format representations and controlled inconsistencies across product fields, designed to evaluate grounding and evidence localization jointly. Along with it, we present \ours (\textbf{S}potting \textbf{P}roduct inc\textbf{O}nsistencies \textbf{T}hrough Multimodal Representation Learning). Our central insight is that detecting an inconsistency and localizing the evidence responsible for it need not be separate objectives: by attaching an InfoNCE contrastive loss to a single specialized token alongside standard cross-entropy generation, we obtain a representation that is simultaneously discriminative enough to classify and expressive enough to localize. This yields one modality-agnostic model grounded over both structured metadata and rendered screenshots, at a fraction of the generated tokens required by comparable approaches. Extensive experiments demonstrate that \ours achieves a 9.1 percentage point improvement in global detection precision over strong baselines fine-tuned on \dataset. The proposed 4B model matches or exceeds specialised single-modality models while demonstrating significant computational efficiency through reduced token generation.
  
\end{abstract}

\section{Introduction}
\label{sec:intro}

  Large Language Models (LLMs)~\cite{brown2020language,touvron2023llama,comanici2025gemini} have evolved
  into Multimodal Large Language Models (MLLMs)~\cite{li2024llava,caffagni2024revolution,tong2024cambrian},
  capable of integrating multiple modalities to address tasks that would be infeasible in unimodal
  settings~\cite{ouyang2022training,shao2024deepseekmath,rafailov2023direct,belcak2025small}. These
  capabilities have given rise to \textit{agentic systems}—autonomous agents that decompose tasks into
  sub-steps and interact with their environment~\cite{tablan2025smarter}. A natural application is web
  navigation~\cite{he-etal-2024-webvoyager}, increasingly deployed in e-commerce to browse, compare, and
  reason over product information. Such decision-making is evidence-grounded by construction: it is only as
  reliable as the multimodal content it rests on, and contradictory evidence propagates silently into the
  decision.
  
  Identifying contradictions between visual and textual representations of the same entity—multimodal
  inconsistency detection—is a problem of grounded perception: it requires deciding whether each claim is
  supported by the surrounding evidence and, when it is not, localizing which element is responsible. It
  arises wherever structured metadata accompanies visual content: e-commerce product pages, digital
  publishing, medical imaging catalogs, and real-estate listings. In each case, information originates from
  disparate sources and may be misaligned, degrading user experience. Given the scale of modern platforms,
  manual verification is not sustainable. We therefore introduce a pipeline for automatic, large-scale
  detection and evidence localization, grounded in e-commerce—a particularly challenging instance where the
  evidence spans product images, descriptions, and specifications—while designing the methodology to
  generalize to other domains.
  
  The difficulty of data acquisition is reflected in the literature: few datasets address this
  task~\cite{yan2025multimodal,selch2025prismm}, and most provide test sets only, which confines evaluation
  to training-free methods and leaves training paradigms for grounding unexplored. We close this gap with a
  scalable pipeline that injects inconsistent information at different field levels, yielding \dataset
  (14{,}000 training and 2{,}000 test samples). Two complementary generation strategies target the visual and
  textual modalities respectively, and each sample is collected in two formats: structured metadata (title,
  bullet points, description) and page screenshots~\cite{liu2025any,ma2024unifying}. Because both formats
  encode identical content, this produces the first benchmark with a one-to-one mapping between
  representations, enabling a controlled evaluation of how the ingestion format itself affects grounding and
  faithfulness.
  
  Building on \dataset, we propose \ours (\textbf{S}potting \textbf{P}roduct inc\textbf{O}nsistencies
  \textbf{T}hrough Multimodal Representation Learning), a training paradigm for grounded VLMs that combines
  next-token prediction with an auxiliary contrastive loss in a unified dual-loss framework. This preserves
  generative capabilities while shaping internal embeddings via supervised contrastive learning, so that a
  single forward pass yields both a consistency decision and the evidence localization supporting it. With
  only 4 billion parameters, \ours outperforms strong baselines fine-tuned on \dataset—themselves an
  improvement over zero-shot frontier models—while remaining computationally efficient through reduced token
  generation. Our contributions are as follows:
  
  \begin{enumerate}
      \item \dataset, a benchmark for evaluating grounding and evidence localization in multimodal records,
      instantiated in e-commerce with each sample provided as both structured metadata and web
      screenshots—the first resource pairing both representations of identical content.
      \item \ours, a unified dual-loss training paradigm coupling generative supervision with contrastive
      representation learning, improving consistency classification and evidence localization across
      single-modality (metadata or screenshots) and multimodal inputs.
      \item Extensive experiments showing our dual-loss framework consistently outperforms baselines
      fine-tuned on identical data, together with a
      field-level analysis of which evidence types remain hardest to ground.
  \end{enumerate}

\vspace{-0.3cm}

\section{Related Work}
\vspace{-0.3cm}
\tit{Multimodal Large Language Models}
Large Language Models (LLMs)~\cite{touvron2023llama,jiang2024mixtral,team2025gemma} have demonstrated remarkable performance and adaptability across diverse tasks~\cite{hong3d,caffagniwiki,kawaharazuka2025vision}. Recent extensions incorporate multimodal capabilities, particularly integrating vision and language (MLLMs)~\cite{caffagni2024revolution,cocchi2025llava,li2024llava,mckinzie2024mm1,sun2023emu,liu2023visual,tong2024cambrian}. Recent advances extend MLLMs beyond visual question answering (VQA) to agentic systems capable of web browsing and tool use~\cite{su2025toolorchestra}, enabling autonomous interaction with digital environments for complex multi-step tasks~\cite{yutori,yang2025adoption,10849561,mansour2025paars}. Such agents can navigate web pages and audit whether displayed content is internally consistent, making multimodal inconsistency detection a natural downstream capability. While these models excel at general tasks due to the vast amounts of data seen during training, specialized models can be developed using smaller, high-quality datasets~\cite{coda2023meta,alpaca}. Recent research investigates how generated data can modify training distributions~\cite{kang-etal-2025-demystifying,abdin2024phi}, with studies showing that even a few carefully selected examples can drastically alter model behavior~\cite{poppisafe}.

\tit{Representation Learning}
The generalization capability of LLMs permits their use in classification tasks~\cite{hendrycks2020measuring,talmor2019commonsenseqa}, utilizing model embeddings to learn discriminative label and embedding representations~\cite{liu2025lamra,lin2024mm,li2026qwen3,vera2025embeddinggemma}. Contrastive learning~\cite{he2020momentum,oord2018representation}, particularly through the InfoNCE loss~\cite{chen2020simple,oord2018representation,khosla2020supervised}, enhances this capability by optimizing the embedding space to maximize similarity between positive pairs while minimizing similarity with negative samples, thereby creating more separable class representations. LLMs can ingest multimodal information in different formats: as raw contextual sequences for LLMs~\cite{cocchi2025augmenting} or as unified screenshot representations~\cite{faysse2024colpali}. However, a structured comparison of how these input modalities impact model performance is absent from the literature. We present an experimental setting that compares models across both input types. These capabilities are particularly valuable in domains where ensuring consistency between visual content and textual descriptions is critical. E-commerce represents a prominent example, where alignment between product images and descriptions directly impacts customer trust.

\tit{Multimodal Inconsistencies Detection}
Early work with LLMs on anomaly detection focused on single modalities at a time. CAVE~\cite{bhagwatkar2025cave} proposed different levels of image-level anomalies, while NLP research addressed inconsistency detection in text summaries~\cite{laban2022summac,wang2020asking}. Recent work~\cite{yan2025multimodal,selch2025prismm} considers multimodal aspects (image and text) across two use cases: (i) peer-review papers, and (ii) webpages with high-density information. Due to data collection complexity, both works provide only test sets for benchmarking existing models. Our work introduces a scalable pipeline to generate both training and test sets. Building on this foundation, we train a dual-loss model to detect and localize inconsistent samples~\cite{huang2024exposing}.

\vspace{-0.3cm}
\section{MIRROR Dataset}
Existing datasets for multimodal inconsistency detection~\cite{yan2025multimodal,selch2025prismm} exhibit limitations in both domain coverage and scale (see Appendix~\ref{app:comparison} for a detailed comparison). To address these constraints, we introduce and release a novel dataset designed to facilitate learning and development in multimodal inconsistency detection. We instantiate the dataset in the e-commerce domain, which provides a rich and challenging testbed due to the diversity of visual and textual content.

\begin{figure}[tb]
\centering
\includegraphics[width=1.0\linewidth]{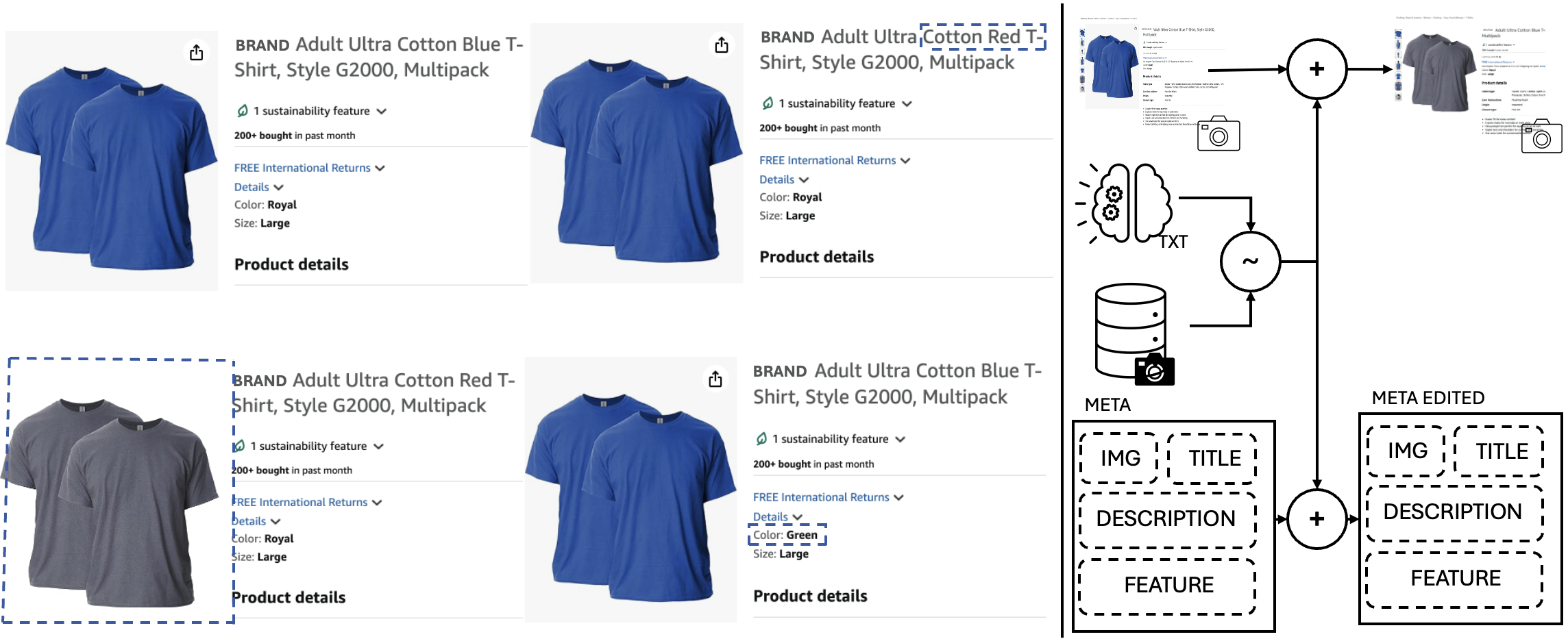}
\caption{
Dataset acquisition pipeline overview.
Left: qualitative visualization of synthetic inconsistency injection across different product fields. Right: diagram illustrating the one-to-one correspondence between metadata and screenshot manipulation pipelines.
}
\label{fig:dataset}
\end{figure}

\tit{Dataset Collection}
Starting from a sample of 8,000 products (source anonymized for the review), we employ two parallel data acquisition approaches to obtain dual information modalities for each product. The first approach performs structured extraction of primary product information from the webpage. Specifically, we extract three textual components: (i) product \TITLE, (ii) \BULLET bullet points with product features, and (iii) \DESCRIPTION raw textual product presentation, along with the main product image displayed. We refer to this modality as \textit{metadata} ingestion mode in subsequent sections. The second approach directly captures screenshots of the product page, encoding the same information in a unified visual format. We refer to this modality as \textit{screenshot} ingestion mode subsequently. All product and brand names are anonymized across both modalities.

\tit{Augmenting Data Pipeline}
Our visual synthetic pipeline artificially injects inconsistencies by retrieving similar images to replace the original image. We extract global visual representations using a CLIP ViT-L/14 model~\cite{radford2021learning} to enable global image matching. 
For image substitution, we use the embeddings of all training images as our retrieval pool and the target sample's image as the query. 
We compute cosine similarity scores to rank potential image matches. To optimize this retrieval process, we leverage the FAISS library~\cite{johnson2019billion} and extract the $top$-$p$ most similar candidates ($p=10$). From these $p$ candidates, we exclude the original image (if present) and randomly sample one image to serve as the inconsistent replacement. By sampling from the $top$-$p$ rather than selecting only the most similar match, we introduce controlled variance into our synthetic data while maintaining semantic relevance.

For textual information, we adopt a complementary approach aimed at creating artificially generated fields that closely resemble authentic ones while injecting inaccurate information to introduce inconsistencies. We consider \TITLE, \BULLET, \DESCRIPTION and follow the approach of Negri~\etal~\cite{negri2025attribute} to generate synthetic information at varying detail levels, leveraging LLMs as powerful generators. The data pipeline enables sample augmentation at multiple field granularities, as illustrated in the left section of Fig.~\ref{fig:dataset}.

\tit{Ingestion Mode}
Combining the data collection and augmentation pipelines enables us to create dual ingestion modes for each sample. As shown in the right panel of Fig.~\ref{fig:dataset}, we can utilize the pipeline to acquire both consistent and inconsistent samples in metadata and screenshot formats. MIRROR is the first multimodal inconsistency detection dataset supporting multiple data types, enabling extensive evaluation of model behavior across different input modalities while maintaining identical information content in different formats. While instantiated on e-commerce product pages, the pipeline design (pairing structured metadata with screenshots and injecting field-level inconsistencies) is domain-agnostic and can be adapted to other settings. This one-to-one correspondence of identical information across different data types extends beyond inconsistency detection, offering insights into optimal information representation strategies for state-of-the-art frontier models.

\section{Proposed Method}
\begin{figure}[t]
\centering
\includegraphics[width=0.84\linewidth]{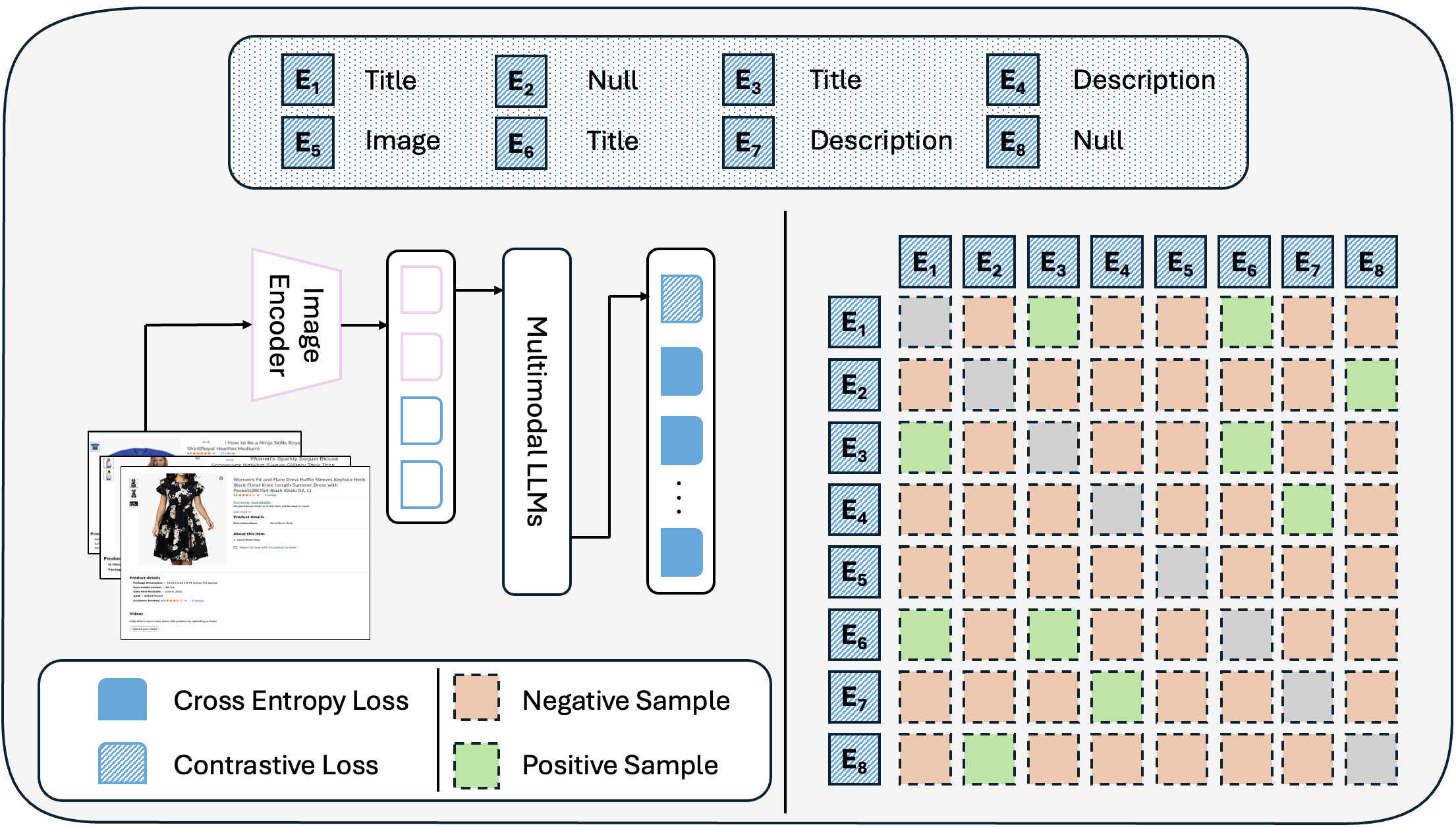}
\caption{
Visual representation of the dual-loss training framework. Left: differential loss application across generated tokens (cross-entropy and contrastive losses on different token outputs). Right: global batch composition illustrating positive and negative embedding pairs for contrastive learning.
}
\vspace{-0.3cm}
\label{fig:method}
\end{figure}

We propose \ours, a training methodology designed to simultaneously detect and localize multimodal inconsistencies. While we instantiate the approach on product detail pages, the formulation is general: given any entity described by co-occurring visual and textual fields, the model identifies which fields, if any, are inconsistent with the remaining content. Our approach makes three key technical contributions: (i) a unified task formulation that frames both detection and localization as a single sequence generation task, (ii) a dual-loss training strategy combining cross-entropy for sequence generation with contrastive learning that aligns field-level representations through a special token as illustrated in Fig.~\ref{fig:method}, and (iii) a flexible architecture capable of processing heterogeneous inputs (structured metadata and screenshots) within a unified framework.

\vspace{-0.3cm}

\tit{Problem Formulation}
Given an entity represented by visual content $\mathcal{I}$ (image or screenshot) and textual metadata $\mathcal{T} = \{t_{\text{title}}, t_{\text{feat}}, t_{\text{desc}}\}$, our goal is to detect inconsistencies and localize them to specific fields. The objective can be then:
\begin{equation}
    y = \arg\max_y \text{MLLM}(y|\mathcal{I},\mathcal{T}).    
\end{equation}
\noindent From the generated output text $y$, detection ($det$) and localization ($loc$) information are extracted.
Particularly
$det \in \{\CON, \INCON\}$ and
$loc \in \{\NOT,$
$\TITLE, \IMAGE, \BULLET, \DESCRIPTION\}$.

\tit{Collapse Model Format in a Single Task}
The proposed task evaluates model performance on both detection and localization simultaneously. The corresponding model output then follows a structured two-part format:
\begin{gather}
\label{eq:global-local}
\texttt{\small{<global>\textit{label\_gl}</global><loc>\textit{label\_loc}</loc>}}.
\end{gather}
Each part extracts label-specific prediction information. Importantly, \texttt{\textit{label\_loc}} token enables implicit inference of global consistency without explicit generation. Given the localization label set ($loc$), a \NOT prediction indicates consistent information, while any other label indicates inconsistency for global metrics. Hence, we can simplify Eq.~\eqref{eq:global-local} into
\begin{gather}
\texttt{\small{<loc>\textit{label\_loc}</loc>}}.
\end{gather}
This task collapsing approach simplifies the optimization objective by unifying the two previously separate tasks into a single streamlined localization task.

\tit{Beyond Next-Token Prediction}
\ours introduces a dual-loss training framework that combines generative and discriminative objectives for inconsistency detection, pairing task-specific supervision with contrastive representation learning. This approach addresses two key challenges: (i) learning discriminative features for fine-grained localization of inconsistencies, and (ii) maintaining generation capability.
\ours leverages the inner model representation to optimize the embedding space and improve generation capability on the final task. The \CONTR token is added to the output format:
\begin{gather}
\texttt{\small{\CONTR<loc>\textit{label\_loc}</loc>}},
\end{gather}
from which the model embedding is extracted for each sample and used to compute the contrastive loss in the global optimization, as shown in the left section of Fig.~\ref{fig:method}. The \CONTR token is generated by the model immediately before the localization label, allowing us to extract its hidden state representation from the final transformer layer. This encourages the model to learn semantically meaningful features before explicit classification. 

The supervised contrastive loss learns discriminative embeddings for localization:
\begin{gather}
\mathcal{L}_{contrastive} = -\log \frac{\sum_{j \in \mathcal{P}(i)} e^{s_{ij}/\tau}}{\sum_{j \in \mathcal{P}(i)} e^{s_{ij}/\tau} + \sum_{k \in \mathcal{N}(i)} e^{s_{ik}/\tau}},
\end{gather}
For sample $i$, we define positive samples $\mathcal{P}(i) = \{j \mid l_j = l_i, j \neq i\}$ as those sharing the same localization label, and negative samples $\mathcal{N}(i) = \{k \mid l_k \neq l_i\}$ as those with different labels. The similarity score $s_{ij} = \mathbf{z}_i^\top \mathbf{z}_j$ computes the dot product between L$2$-normalized embeddings $\mathbf{z}_i, \mathbf{z}_j \in \mathbb{R}^d$, and $\tau = 0.07$ is the temperature scaling parameter. The loss maximizes agreement with positive samples while minimizing it with negatives, following the InfoNCE framework~\cite{chen2020simple} with multiple positives per anchor. We extract the multimodal embedding $\mathbf{z}_i, \mathbf{z}_j$ considering the last hidden state of the MLLM for the \CONTR token for each sample. To increase global batch size, we gather embeddings across all GPUs during distributed training, yielding a global batch of size $G \times B$ where $G$ is the number of GPUs and $B$ is the per-GPU batch size. This ensures sufficient positive and negative pairs for effective contrastive learning, particularly for not balanced localization classes. Our contrastive approach, unlike CLIP~\cite{radford2021learning}, extracts embedding to perform contrastive learning from a MLLM model that early-fuses visual and textual information. Moreover, we leverage multiple positives per sample when they are available in the batch using explicit supervision from localization labels rather than natural image-text pairing. This makes it suitable for multi-class classification where multiple samples may belong to the same class within a batch, as shown in the right section of Fig.~\ref{fig:method}.
At the same time, to preserve the capabilities of the model to generate text, we apply cross-entropy loss across all generated tokens, including the special \CONTR token. This loss component measures the divergence between the predicted probability distribution and the ground truth for each token:
\begin{gather}
\mathcal{L}_{cross\_entropy} = - \sum_{c=1}^M y_{o,c} \log(p_{o,c}),
\end{gather}
where $M$ denotes the number of classes in the vocabulary, $y_{o,c}$ is the binary indicator ($0$ or $1$) for whether class $c$ is the correct token for position $o$, and $p_{o,c}$ represents the model's predicted probability for class $c$. Under one-hot encoding, only the true class contributes to the summation, yielding the negative log-likelihood of the correct token.
Our final objective combines two complementary loss:
\begin{gather}
\mathcal{L}_{tot} = \lambda * \mathcal{L}_{cross\_entropy} + (1-\lambda) * \mathcal{L}_{contrastive}
\end{gather}
where the hyperparameter $\lambda$ balances the contribution of the two loss components, with $(1-\lambda)$ and $\lambda$ summing to $1$. The cross-entropy component maintains the generative capability of the model, while the contrastive component encourages learning semantically meaningful embeddings before explicit classification.

\tit{Unify Screenshot and Metadata Training}
Considering a data pipeline with information from screenshots and metadata, we produce a single flexible model capable of processing both input modalities. Unlike specialized models, it does not require data in a specific modality, increasing flexibility and reducing constraints in acquiring evaluation data. To prevent data contamination, where the model learns spurious correlations by observing identical products in different formats, we employ a \textit{modality-assignment sampling strategy}. At the beginning of each training epoch, we randomly assign each product $p$ in the dataset to either metadata or screenshot format: $m_p^{(e)} \sim \text{Bernoulli}(0.5)$, where $m_p^{(e)} \in \{\text{metadata}, \text{screenshot}\}$. 
We employ an equal probability of $p=0.5$ for selecting between the two modalities during training. This design choice serves multiple purposes. First, it ensures that the
  model receives balanced exposure to both input modalities throughout the training process, preventing it from developing a bias toward one format over the other. Second, by
  alternating between modalities with uniform probability, we reduce the risk of the model overfitting to the specific characteristics of a single input format or memorizing
  particular product instances that might be more easily identifiable in one modality. Finally, this stochastic alternation encourages the model to learn robust,
  modality-agnostic representations that generalize across both input types, as the model cannot rely on modality-specific shortcuts

\section{Experiments}

\begin{table*}[t]
  \centering
  \caption{
  Zero-shot evaluation comparing text-only versus text-and-image metadata inputs, reported as the best (max) performance observed over $n{=}5$ frontier models. Each configuration uses structured metadata; the first row provides only textual fields, while the second adds the product image.
  }
  \setlength{\tabcolsep}{.4em}
  \resizebox{0.84\linewidth}{!}{%
  \begin{tabular}{l ccc ccc}
   \toprule
    & \multicolumn{3}{c}{\textbf{Global Metrics}} & \multicolumn{3}{c}{\textbf{Localization Metrics}} \\
    \cmidrule(lr){2-4} \cmidrule(lr){5-7}
     \textbf{Input Configuration} & Precision & Recall & F1-score & Precision & Recall & F1-score \\
    \midrule
     Metadata (text only)    & 64.2 & 61.4 & 61.4 & 44.6 & 45.1 & 41.3 \\
     Metadata (text + image) & 69.7 & 67.3 & 66.9 & 54.9 & 51.6 & 48.3 \\
  \bottomrule
  \end{tabular}%
  }%
\label{tab:metadata_gap}
\vspace{-0.35cm}
\end{table*}

\begin{table*}[h]
  \centering
  \caption{
  Comprehensive zero-shot performance evaluation on test set across different model families. Upper section: metadata-based evaluation; lower section: screenshot-based evaluation. Closed-weight results are reported as the best (max) performance observed over $n{=}5$ models (Claude Haiku 4.5~\cite{claude-4}, Claude Sonnet 3.7~\cite{claude-37}, Nova Lite 2.0~\cite{nova2}, Nova Pro 1.0~\cite{nova1}, Nova Premier 1.0~\cite{novapremier}).
  }
  \setlength{\tabcolsep}{.4em}
  \resizebox{0.88\linewidth}{!}{%
  \begin{tabular}{l ccc ccc}
   \toprule
    & \multicolumn{3}{c}{\textbf{Global Metrics}} & \multicolumn{3}{c}{\textbf{Localization Metrics}} \\
    \cmidrule(lr){2-4} \cmidrule(lr){5-7}
     \textbf{Model} & Precision & Recall & F1-score & Precision & Recall & F1-score \\
    \midrule
    \rowcolor{lightgray}
    \multicolumn{7}{l}{\textit{Zero-shot Evaluated on Metadata}} \\
     Closed-weight baselines ($n{=}5$) & 69.7 & 67.3 & 66.9 & 54.9 & 51.6 & 48.3 \\
     Qwen-3-VL 4B~\cite{bai2025qwen2} & 66.3 & 66.3 & 66.2 & 38.4 & 37.5 & 35.8 \\
     Qwen-3-VL 8B~\cite{bai2025qwen2} & 64.8 & 65.0 & 64.8 & 38.0 & 37.7 & 36.8 \\
    \midrule
    \rowcolor{lightgray}
    \multicolumn{7}{l}{\textit{Zero-shot Evaluated on Screenshot}} \\
     Closed-weight baselines ($n{=}5$) & 60.2 & 60.4 & 59.9 & 38.1 & 38.0 & 35.2 \\
     Qwen-3-VL 4B~\cite{bai2025qwen2} & 64.5 & 58.5 & 55.9 & 32.7 & 26.2 & 22.8 \\
     Qwen-3-VL 8B~\cite{bai2025qwen2} & 63.9 & 60.2 & 58.9 & 34.3 & 42.7 & 37.3 \\
  \bottomrule
  \end{tabular}%
  }%
\label{tab:supp_no_cot}
\vspace{-0.2cm}
\end{table*}

\vspace{-0.2cm}
\tit{Evaluation Metrics}
We evaluate on the \dataset test set (2,000 samples, evenly split between consistent and inconsistent), always specifying whether the input is screenshots or metadata—a distinction our paired construction makes measurable, since both formats encode same content. We report three increasingly demanding views of performance. \textit{Detection} treats the problem as binary presence/absence and reports Precision, Recall, and F1-score. \textit{Localization} additionally requires naming the offending element across five classes (\NOT, \TITLE, \IMAGE, \BULLET, \DESCRIPTION), with the same metrics computed globally.
Because global scores can mask field-specific blind spots, we introduce \textit{Fine-grained Precision}, which decomposes localization per field and reveals which inconsistency types are genuinely difficult rather than merely rare.

\vspace{-0.2cm}
\begin{table*}[b]
  \centering
  \caption{
  Performance evaluation on test set using \textbf{metadata} inputs. Global metrics assess binary classification of inconsistency presence, whereas localization metrics evaluate correct field-level defect identification. All models are built on \dataset starting from Qwen-3-VL 4B~\cite{bai2025qwen2}.
  }
  \setlength{\tabcolsep}{.4em}
  \resizebox{0.88\linewidth}{!}{%
  \begin{tabular}{l ccc ccc}
   \toprule
    & \multicolumn{3}{c}{\textbf{Global Metrics}} & \multicolumn{3}{c}{\textbf{Localization Metrics}} \\
    \cmidrule(lr){2-4} \cmidrule(lr){5-7}
     \textbf{Model} & Precision & Recall & F1-score & Precision & Recall & F1-score \\
    \midrule
    Qwen-3-VL 4B zero-shot & 66.3 & 66.3 & 66.2 & 38.4 & 37.5 & 35.8 \\
     \midrule
    Qwen-3-VL 4B last 4 layers & 68.2 & 66.0 & 65.7 & 31.6 & 45.2 & 36.9 \\
    Qwen-3-VL 4B LoRA ft~\cite{hu2022lora} & 69.5 & 69.0 & 68.1 & 54.5 & 42.5 & 41.7 \\
    Qwen-3-VL 4B full ft & 74.8 & 72.0 & 71.7 & 57.9 & 54.2 & 50.2 \\
    \textbf{\ours{} 4B (Ours)} collapsed & 78.9 & 71.7 & 70.7 & \textbf{67.8} & 64.7 & 58.6 \\
    \rowcolor{OurColor}
    \textbf{\ours{} 4B (Ours)} collapsed + contrastive & \textbf{83.9} & \textbf{81.5} & \textbf{81.4} & 66.3 & \textbf{68.5} & \textbf{66.0} \\
  \bottomrule
  \end{tabular}%
  }%
  \vspace{+0.2cm}
\label{tab:metadata_new}
\vspace{-0.35cm}
\end{table*}

\tit{Zero-Shot Reference Baseline}
To set a reference baseline for our method, we run experiments with five closed-weight models in a zero-shot setting: Claude Haiku 4.5~\cite{claude-4}, Claude Sonnet 3.7~\cite{claude-37}, Nova Lite 2.0~\cite{nova2}, Nova Pro 1.0~\cite{nova1}, and Nova Premier 1.0~\cite{novapremier}. 
Table~\ref{tab:metadata_gap} reports the best performance observed across these models under two metadata configurations: the first row uses textual information only, while the second incorporates the image component, transforming the task from a unimodal (text-only) to a multimodal (text + image) setting. The results demonstrate that the inclusion of visual information consistently improves detection performance compared to text-only configurations. This finding underscores the inherently multimodal nature of the task and motivates the design of our dual-injection pipeline, which operates at both the visual and textual levels to generate realistic multimodal inconsistencies.
This analysis is performed exclusively for metadata configurations, as image information cannot be removed from screenshots, where visual content is inherently embedded in the global representation of each sample.

\tit{Metadata vs Screenshot Input Type}
The distinctive structure of \dataset allows us to assess identical model configurations across different input modalities. This particular one-to-one correspondence establishes, to our knowledge, the first evaluation framework that directly compares raw information inserted into the model context against screenshots containing the same information. 
Importantly, Table~\ref{tab:supp_no_cot} provides the full zero-shot breakdown underlying the reference baseline, encompassing both open-source and closed-source models across different input modalities. The upper section reports results using metadata as input, while the lower section presents results obtained from screenshots. Notably, Qwen-3-VL 4B~\cite{bai2025qwen2} in its zero-shot configuration achieves global metrics that approach the best performance of closed-weight frontier models, establishing it as a strong starting point for task-specific fine-tuning. Based on these findings, we adopt Qwen-3-VL 4B as the base model for all subsequent experiments.

Table~\ref{tab:metadata_new} demonstrates performance on metadata-based inputs, whereas Table~\ref{tab:screenshot_results} shows performance on screenshot-based inputs for the same models.
\noindent Both tables present progressively more expressive training regimes starting from Qwen-3-VL 4B: (i)~unfreezing only the last 4 layers of the LLM, (ii)~applying LoRA fine-tuning~\cite{hu2022lora} to different model components, and (iii)~applying full fine-tuning with cross-entropy loss to all LLM weights. The final two rows present the proposed approach, with the last row integrating both key contributions: task collapsing and contrastive loss integration.

\begin{table*}[t]
  \vspace{-0.35cm}
  \centering
  \caption{
  Performance evaluation on test set using \textbf{screenshot} inputs. Global metrics assess binary classification of inconsistency presence, whereas localization metrics evaluate correct field-level defect identification. All models are built on \dataset starting from Qwen-3-VL 4B~\cite{bai2025qwen2}.
  }
  \setlength{\tabcolsep}{.4em}
  \resizebox{0.88\linewidth}{!}{%
  \begin{tabular}{l ccc ccc}
   \toprule
    & \multicolumn{3}{c}{\textbf{Global Metrics}} & \multicolumn{3}{c}{\textbf{Localization Metrics}} \\
    \cmidrule(lr){2-4} \cmidrule(lr){5-7}
     \textbf{Model} & Precision & Recall & F1-score & Precision & Recall & F1-score \\
    \midrule
    Qwen-3-VL 4B zero-shot & 64.5 & 58.5 & 55.9 & 32.7 & 26.2 & 22.8 \\
     \midrule
    Qwen-3-VL 4B last 4 layers & 69.2 & 68.9 & 69.0 & 34.3 & 39.2 & 36.2 \\
    Qwen-3-VL 4B LoRA ft~\cite{hu2022lora} & 72.1 & 71.0 & 71.4 & 42.1 & 39.9 & 41.1 \\
    Qwen-3-VL 4B full ft & 87.0 & 85.0 & 84.9 & 50.6 & 64.0 & 53.5 \\
    \textbf{\ours{} 4B (Ours)} collapsed & 88.1 & 87.0 & 87.0 & 65.6 & 66.7 & 64.7 \\
    \rowcolor{OurColor}
    \textbf{\ours{} 4B (Ours)} collapsed + contrastive & \textbf{94.5} & \textbf{94.5} & \textbf{94.5} & \textbf{85.2} & \textbf{83.5} & \textbf{84.0} \\
  \bottomrule
  \end{tabular}%
  }%
\label{tab:screenshot_results}
\vspace{-0.35cm}
\end{table*}

\vspace{-0.3cm}
\tit{Metadata Model}
Training only the final four layers proves insufficient to significantly impact model metrics. This suggests that the model requires a deeper optimization of weights to effectively map the concept of inconsistency to its internal representations. This observation is further supported by subsequent results, where greater model flexibility to learn the task enhances both representation quality and overall performance. Each considered training variation yields progressive performance improvements. Specifically, the contribution of contrastive loss increases global precision by 9.1 percentage points (from 74.8 to 83.9) compared to the full fine-tuning baseline on the same data.

\vspace{-0.3cm}
\tit{Screenshots Model}
Unlike metadata, which ingests sample information sequentially within the model context, screenshots present information sparsely distributed in different zones across the image. Consequently, the contrastive component contributes substantially to changing the model knowledge representation, yielding a 6.4 percentage point improvement in consistency detection precision compared to the configuration without this component (from 88.1 to 94.5). Notably, the impact on localization is even more pronounced, with a 19.6 percentage point boost (from 65.6 to 85.2).

\vspace{-0.3cm}
\begin{table*}[h]
  \centering
  \caption{
   Test set performance comparison between modality-specific models trained independently on either screenshots or metadata, and a unified model trained on both modalities (Mixture Data). The upper section reports results on screenshot inputs; the lower section reports results on metadata inputs.
  }
  \setlength{\tabcolsep}{.4em}
  \resizebox{0.88\linewidth}{!}{
  \begin{tabular}{l c ccc c ccc}
   \toprule
    & & \multicolumn{3}{c}{\textbf{Global Metrics}} & & \multicolumn{3}{c}{\textbf{Localization Metrics}} \\
    \cmidrule{3-5} \cmidrule{7-9}
     \textbf{Model} & & Precision & Recall & F1-score & & Precision & Recall & F1-score \\
    \midrule
    \rowcolor{lightgray}
    \textit{Evaluated on Screenshot Data} & & & & & & & &  \\
    Qwen-3-VL 4B zero-shot~\cite{bai2025qwen2} & & 64.5 & 58.5 & 55.9 & & 32.7 & 26.2 & 22.8 \\

    \textbf{\ours} Trained Only on Screenshot Data & & 94.5 & 94.5 & 94.5 & & 85.2 & 83.5 & 84.0 \\
    \rowcolor{OurColor}
    \textbf{\ours} Trained on Mixture Data & & 94.6 & 94.5 & 94.5 & & 87.3 & 87.2 & 87.2\\    \midrule
    \rowcolor{lightgray}
    \textit{Evaluated on Metadata Data} & & & & & & & &  \\
    Qwen-3-VL 4B zero-shot~\cite{bai2025qwen2} & & 66.3 & 66.3 & 66.2 & & 38.4 & 37.5 & 35.8 \\

    \textbf{\ours} Trained Only on Metadata Data & & 83.9 & 81.5 & 81.4 & & 66.3 & 68.5 & 66.0 \\
    \rowcolor{OurColor}
    \textbf{\ours} Trained on Mixture Data & & 82.3 & 81.7 & 81.8 & & 63.4 & 67.2 & 64.8 \\    \midrule
  \end{tabular}
  }
\label{tab:screen_meta}
\vspace{-0.1cm}
\end{table*}

\vspace{-0.1cm}
\tit{Unify Model for Different Data Types}
We observe performance degradation when training the model on one input type and evaluating on another, resulting in a distribution mismatch between training and evaluation data. In Table~\ref{tab:screen_meta}, we present a single unified multi-modality model that achieves comparable performance with specialized single-modality models when tested on both modalities. This demonstrates feasibility of extending to additional modalities.
Notably, the unified model outperforms the specialized screenshot model on localization metrics, achieving improvements of 2.1 points in precision (87.3 vs. 85.2) and 3.7 points in recall (87.2 vs. 83.5). Moreover, the model evaluated on web screenshots achieves higher performance compared to the metadata-based one.
\vspace{-0.3cm}

\section{Conclusion}

We present \dataset, the largest dataset for multimodal inconsistency detection using controlled synthetic inconsistencies with both training and test splits, addressing a critical gap in the literature. Building upon this resource, we develop \ours, a multimodal LLM capable of detecting and localizing inconsistent information in high-density pages, operating seamlessly across both metadata and screenshot input modalities. Through extensive experiments, we demonstrate that our approach achieves superior performance over strong baselines fine-tuned on the MIRROR dataset, establishing a new benchmark for scalable multimodal quality assurance. Furthermore, our dual-injection pipeline for synthetic data generation provides a reproducible and scalable framework that can be extended to new domains and inconsistency types with minimal adaptation. We believe this work lays a solid foundation for future research in automated multimodal inconsistency detection and localization.

\bibliographystyle{plain}
\bibliography{reference/reference}

\appendix

\section{Limitations and Future Work}

This work contributes at multiple levels, both with a dataset (\dataset) and a method (\ours), each with its own limitations. First, \dataset is built from synthetically generated inconsistencies rather than naturally occurring errors. Synthetic generation is what makes the dataset possible: it affords precise control over inconsistency type and location, and is currently the only scalable route given the scarcity of annotated real-world data. It may nonetheless fail to capture the full distribution and subtlety of errors encountered in practice.
As a preliminary check on whether this gap invalidates our conclusions, we ran a small held-out evaluation on 800 real-world e-commerce pages containing naturally occurring inconsistencies. The ranking observed on \dataset is preserved: zero-shot, fully fine-tuned, and \ours reach global F1-scores of $43.4$, $64.8$, and $70.8$ respectively. We stress that these absolute values are \textit{not} comparable to those on synthetic data: the real set has a deliberately imposed $20\%$ inconsistency rate rather than a balanced one, and naturally occurring errors are subtler than injected ones. The only claim we draw from it is that the relative advantage of \ours survives the transfer.

Second, our methodology is formulated in domain-agnostic terms, yet the empirical evaluation is conducted exclusively on e-commerce product pages. Generalizing to other domains where multimodal consistency is critical (\eg, digital publishing, medical imaging catalogs, or real-estate listings) requires domain-specific datasets and dedicated evaluation. We believe the scalable pipeline introduced with \dataset provides a blueprint for such extensions in future works.

\section{Extended Experimentation}

\subsection{Implementation and training details}
We initialize our model from Qwen3-VL-4B-Instruct\footnote{https://huggingface.co/Qwen/Qwen3-VL-4B-Instruct}. Unless otherwise specified, all trained models freeze the visual encoder and MLP adapter, training only the language model component. Training employs the AdamW optimizer~\cite{loshchilov2017decoupled} with a learning rate of ${2 \times 10^{-6}}$, cosine learning rate scheduler, and weight decay of $0.01$. We use a global batch size of 64 for all configurations. All experiments are conducted on a single node equipped with 8 NVIDIA A100 GPUs with 40GB VRAM.

\vspace{-0.1cm}
\subsection{Ablation Studies}
\vspace{-0.1cm}

\tit{Weighted dual-loss contribution} 
The proposed dual loss approach uses a $\lambda$ value to balance different loss contributions. In Table~\ref{tab:ablation1}, we provide a result analysis at the changing of this hyper-parameter. 
Performance wise we observe the best configuration with $\lambda=0.8$. That value underlines the necessity to give more weight to the cross entropy loss to not lose the generative capability of the model. At the same time, contrastive loss acts as an auxiliary loss to manipulate the model embedding knowledge representation that boosts final generation performance.

\begin{table}[t]
  \centering
  \caption{
  Impact analysis of $\lambda$ weighting parameter on individual loss components. Performance metrics evaluated on test set with screenshot-based inputs.
  }
  \vspace{0.1cm}
  \setlength{\tabcolsep}{.2em}
  \resizebox{0.88\linewidth}{!}{%
  \begin{tabular}{l c c c ccc c ccc}
   \toprule
    & & & & \multicolumn{3}{c}{\textbf{Global Metrics}} & & \multicolumn{3}{c}{\textbf{Localization Metrics}} \\
    \cmidrule{5-7} \cmidrule{9-11}
    & $\mathcal{L}_{contr}$ & $\lambda$ & & Precision & Recall & F1-score & & Precision & Recall & F1-score \\
    \midrule
    Qwen-3-VL 4B full ft (w/o \small{\CONTR} token) & \xmark & - & & 87.0 & 85.0 & 84.9 & & 50.6 & 64.0 & 53.5 \\
    Qwen-3-VL 4B full ft (w/ \small{\CONTR} token) & \xmark & - & & 88.2 & 87.3 & 87.2 & & 66.9 & 68.5 & 66.4 \\ 
    \hspace{0.3cm} & \cmark & 0.2 & & 93.0 & 93.4 & 93.0 & & 81.6 & 81.3 & 80.8 \\
    \hspace{0.3cm} & \cmark & 0.4 & & 94.0 & 94.0 & 94.0 & & 83.2 & 82.8 & 82.8 \\
    \hspace{0.3cm} & \cmark & 0.6 & & 93.5 & 93.5 & 93.5 & & 83.8 & 83.0 & 83.3 \\
    \rowcolor{OurColor}
    \textbf{\ours (Ours)} & \cmark & 0.8 & & \textbf{94.5} & \textbf{94.5} & \textbf{94.5} & & \textbf{85.2} & \textbf{83.5} & \textbf{84.0} \\ 
  \bottomrule
  \end{tabular}
  }
  \label{tab:ablation1}
\end{table}

  \begin{table}[h]
    \centering
    \caption{
    Fine-grained precision evaluation on test set using screenshot representations as model inputs. Field-level metrics
  reported for \TITLE, \BULLET, and \DESCRIPTION to provide detailed localization performance analysis for each
  inconsistency type.
    }
    \vspace{0.1cm}
    \setlength{\tabcolsep}{.4em}
    \resizebox{0.8\linewidth}{!}{
    \begin{tabular}{l c ccc}
     \toprule
      & & \multicolumn{3}{c}{\textbf{Fine-grained Precision}} \\
      \cmidrule{3-5}
      & & Title & Features & Description \\
      \midrule
      Qwen-3-VL 4B zero-shot~\cite{bai2025qwen2} & & 64.3 & 23.0 & 26.7 \\
      Qwen-3-VL 4B full ft~\cite{bai2025qwen2} & & 72.3 & 21.7 & 15.9 \\
      
      \textbf{\ours 4B (Ours)} collapsed & & 56.4 & 54.2 & 21.9 \\
      \textbf{\ours 4B (Ours)} collapsed (w/ \small{\CONTR} token) & & 65.4 & 53.2 & 18.7 \\
      
      \rowcolor{OurColor}
      \textbf{\ours 4B (Ours)} collapsed + contrastive & & \textbf{74.3} & \textbf{70.8} & \textbf{68.7} \\
    \bottomrule
    \end{tabular}
    }
    \label{tab:finegrained}
  \end{table}

\tit{Fine-grained Precision}
For completeness, Table~\ref{tab:finegrained} evaluates baseline methods and our approach at the field level. The difficulty of the localization task varies significantly across different fields. Specifically, detecting inconsistent information in the title field is less complex compared to the description field, where substantially more information is present. 
Image-level inconsistencies are localized almost perfectly by every trained variant and are therefore omitted here; the table reports the three textual fields, where localization difficulty concentrates. Across these, the contrastive loss brings performance into the 70\% range (74.3 / 70.8 / 68.7).

\begin{figure*}[t]
\centering
\begin{minipage}{0.48\linewidth}  %
\begin{minipage}{0.58\linewidth}
\includegraphics[width=\linewidth]{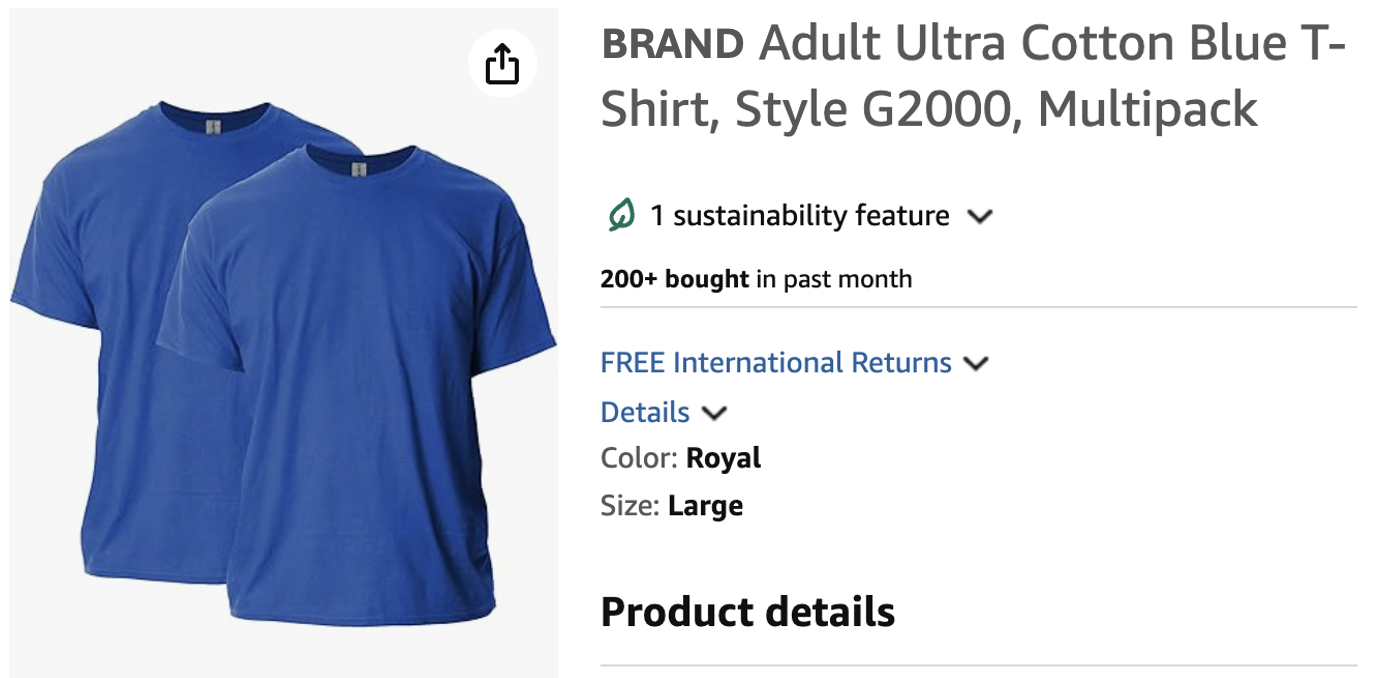}
\end{minipage}
\hfill
\begin{minipage}{0.4\linewidth}
\scriptsize{
\textbf{Qwen-3-VL}:\\
\TITLE \textcolor{red}{\xmark} \\
\textbf{\ours:}\\
\NOT \textcolor[HTML]{00b050}{\cmark}
}
\end{minipage}
\end{minipage}
\hfill
\begin{minipage}{0.48\linewidth}  %
\begin{minipage}{0.58\linewidth}
\includegraphics[width=\linewidth]{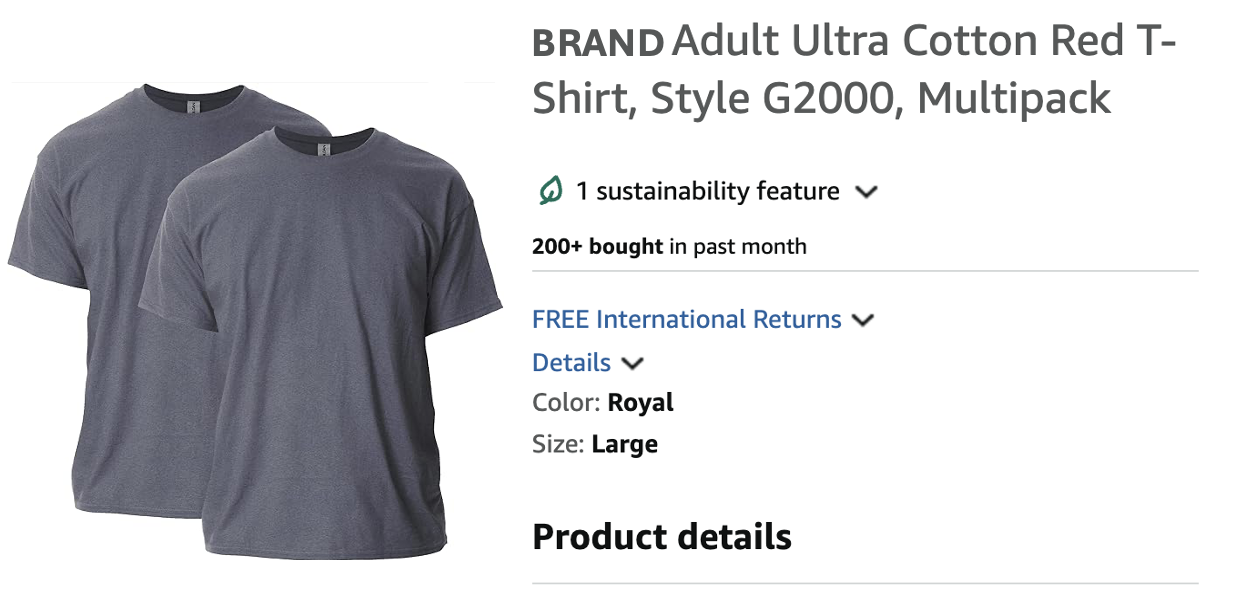}
\end{minipage}
\hfill
\begin{minipage}{0.4\linewidth}
\scriptsize{
\textbf{Qwen-3-VL}:\\
\TITLE \textcolor{red}{\xmark} \\
\textbf{\ours:}\\
\IMAGE \textcolor[HTML]{00b050}{\cmark}
}
\end{minipage}
\end{minipage}

\vspace{+0.1cm}

\begin{minipage}{0.48\linewidth}  %
\begin{minipage}{0.58\linewidth}
\includegraphics[width=\linewidth]{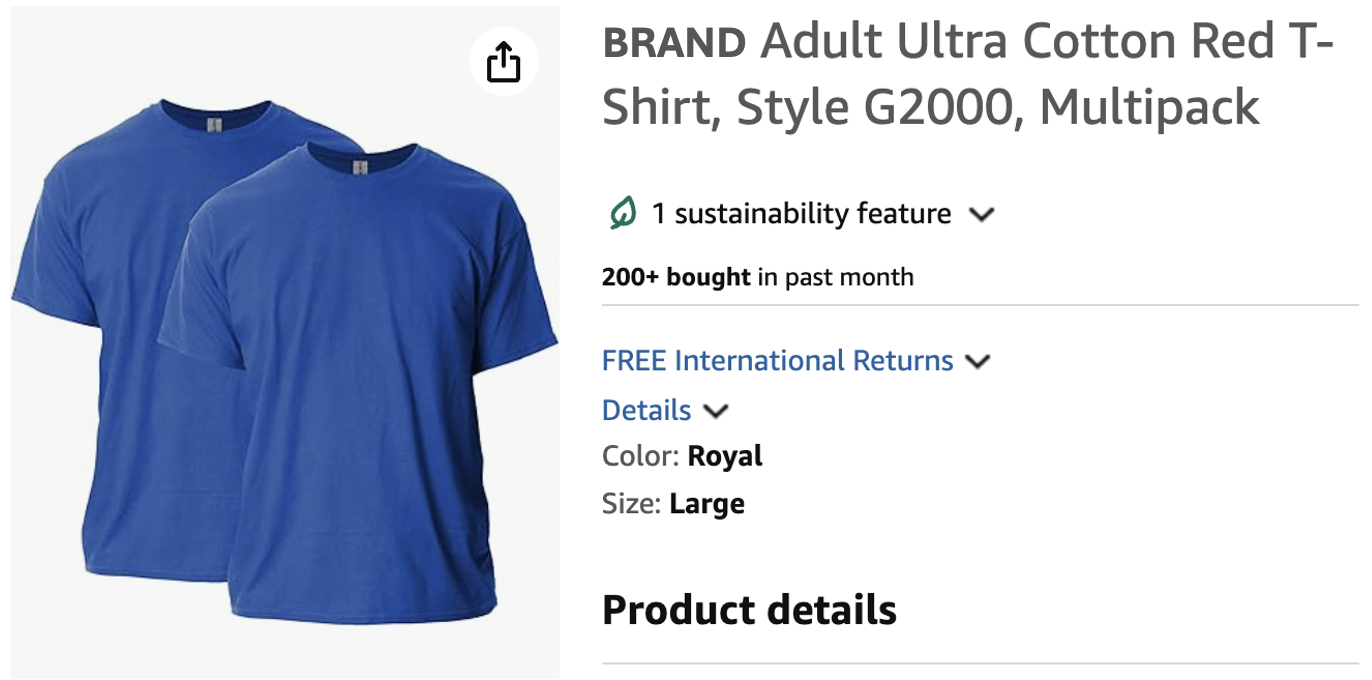}
\end{minipage}
\hfill
\begin{minipage}{0.4\linewidth}
\scriptsize{
\textbf{Qwen-3-VL}:\\
\DESCRIPTION \textcolor{red}{\xmark} \\
\textbf{\ours:}\\
\TITLE \textcolor[HTML]{00b050}{\cmark}
}
\end{minipage}
\end{minipage}
\hfill
\begin{minipage}{0.48\linewidth}  %
\begin{minipage}{0.58\linewidth}
\includegraphics[width=\linewidth]{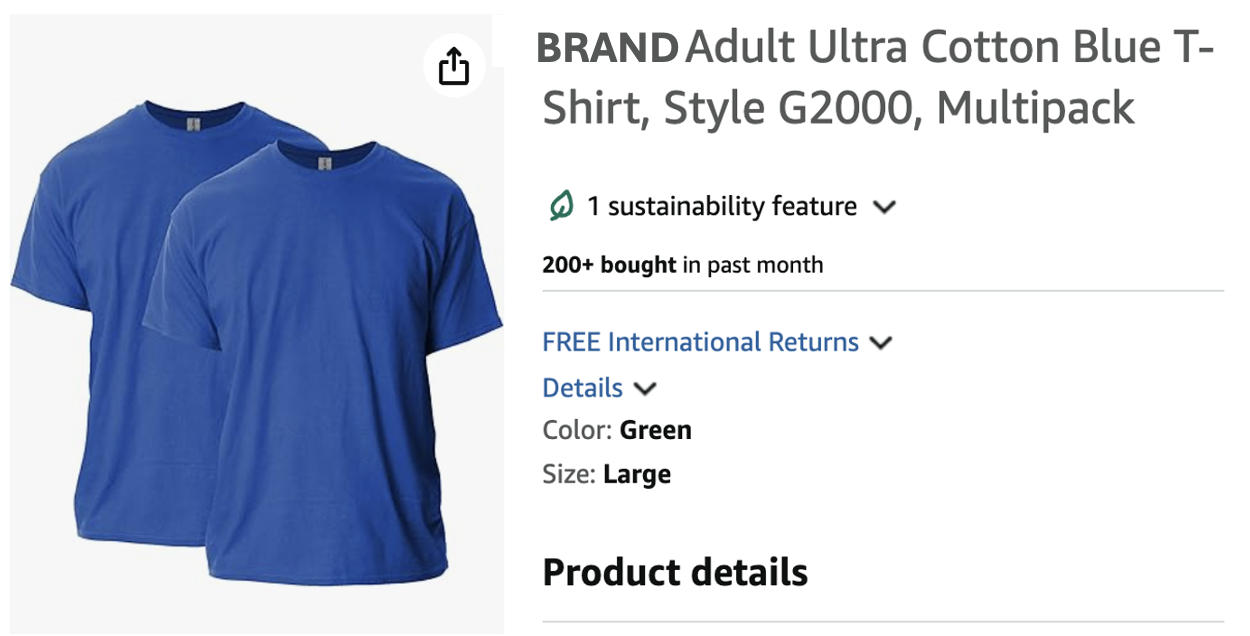}
\end{minipage}
\hfill
\begin{minipage}{0.4\linewidth}
\scriptsize{
\textbf{Qwen-3-VL}:\\
\NOT \textcolor{red}{\xmark} \\
\textbf{\ours:}\\
\BULLET \textcolor[HTML]{00b050}{\cmark}
}
\end{minipage}
\end{minipage}

\vspace{0.1cm}
\caption{Qualitative inconsistency localization results comparing \ours predictions with Qwen-3-VL zero-shot outputs.}
\label{fig:qualitatives_main}
\vspace{-0.14cm}
\end{figure*}

\tit{Quality Results}
In Fig.~\ref{fig:qualitatives_main}, we present qualitative localization results from the test set, comparing \ours against a zero-shot baseline. In the top-left corner we have the consistent sample (unaltered) in which our model correctly finds no inconsistent information. In the other three cases, different inconsistencies are present among different field levels. 

For instance, in the bottom-left example, the \texttt{\small{Title}} field describes a red t-shirt, while the image and remaining textual metadata consistently indicate a different color (blue). Given this mismatch, \ours successfully identifies and localizes the inconsistent information. Overall, our approach demonstrates superior performance in field-level defect localization.

\section{Comparison with Existing Datasets}
\label{app:comparison}
Table~\ref{tab:dataset} presents a comparison of existing datasets for multimodal inconsistency detection. We identify PRISMM-Bench~\cite{selch2025prismm} and MMIR~\cite{yan2025multimodal} as the only publicly available datasets containing multimodal inconsistency information.
Both datasets consist exclusively of test sets without corresponding training data, which precludes the development of supervised training strategies and restricts approaches to training-free methods. In contrast, \dataset overcomes this limitation through our scalable data generation pipeline, which produces 2,000 test samples and 14,000 training samples. To prevent potential bias between manipulated and pristine samples, we maintain a balanced distribution of consistent and inconsistent samples.
\begin{table}[h]
  \vspace{-0.2cm}
  \centering
  \caption{
  Dimensional comparison between \dataset and previously published datasets containing multimodal inconsistency information.
  }
  \label{tab:dataset}
  \centering
  \setlength{\tabcolsep}{.2em}
  \resizebox{0.56\linewidth}{!}{
\begin{tabular}{lccc}
   \toprule
    \textbf{Dataset} & \textbf{Public} & \textbf{Training Set} & \textbf{Test Set} \\
    \midrule
    PRISMM-Bench~\cite{selch2025prismm} & \cmark & \xmark & 262 \\
    MMIR~\cite{yan2025multimodal} & \cmark & \xmark & 534 \\
    \rowcolor{OurColor}
    \textbf{\dataset (Ours)} & \cmark & 14K & 2K \\
    \rowcolor{OurColor} 
    \hspace{1.0em} \textit{Consistent sample} & & 7K & 1K \\
    \rowcolor{OurColor} 
    \hspace{1.0em} \textit{Inconsistent sample} & & 7K & 1K \\
  \bottomrule
\end{tabular}
\vspace{-0.6cm}

  }
  \label{tab:data_stats}
\end{table}

\section{Inference Cost Analysis}
In Table~\ref{tab:token}, we analyze how different models from distinct architectural families process different modalities. When comparing input token counts, some model families tokenize inputs more granularly, yet produce responses with fewer output tokens using identical prompts. Moreover, \ours is a specialized model designed to address the task and achieve high performance with minimal output tokens. This computational efficiency makes the approach suitable for high-throughput inference scenarios.
\vspace{-0.2cm}

\section{Prompt Ingestion Mode}
To facilitate reproducibility, we provide the complete prompt templates used for training and evaluating our proposed models. Fig.~\ref{fig:prompt_metadata} presents the metadata-based prompt template, while Fig.~\ref{fig:prompt_screenshot} presents the screenshot-based prompt template.
The primary distinction between these templates lies in information representation: the metadata prompt explicitly incorporates textual information within the model context, whereas the screenshot prompt leverages visual representations that inherently encode this textual content.
During unified model training, we dynamically select the appropriate prompt template based on the input modality of each sample. During evaluation, we maintain consistent prompt structures without modification.
Moreover, when evaluating zero-shot models, we prepend defect definitions to enhance their knowledge about inconsistent information. We do not apply this approach to trained models, as these models inherently learn to understand inconsistency patterns during the weight optimization process and develop internal representations of different defect categories.

\section{Additional Experimental Analysis}

\begin{table}[h]
  \centering
  \vspace{0.1cm}
  \caption{
  Analysis of token efficiency for input processing and output generation across different model families and multiple data ingestion mode configurations. Closed-weight token counts are reported as the observed [min, max] interval over $n{=}2$ models (Claude Haiku 4.5~\cite{claude-4}, Nova Pro 1.0~\cite{nova1}).
  }
  \setlength{\tabcolsep}{.4em}
  \resizebox{0.7\linewidth}{!}{
  \begin{tabular}{lccc}
   \toprule
    \textbf{Model} & \textbf{Ingestion Mode} & \textbf{Input Tokens} & \textbf{Output Tokens} \\
    \midrule
    \rowcolor{lightgray}
    \multicolumn{4}{l}{\textit{Closed-weight Models}} \\
    Closed-weight baselines ($n{=}2$) & Metadata & 830\,--\,1747 & 103\,--\,192 \\
    Closed-weight baselines ($n{=}2$) & Screenshot & 1665\,--\,2515 & 105\,--\,203 \\
    \midrule
    \rowcolor{lightgray}
    \multicolumn{4}{l}{\textit{Open-weight Models}} \\
    Qwen-3-VL 4B~\cite{bai2025qwen2} & Metadata & 992 & 420 \\
    Qwen-3-VL 4B~\cite{bai2025qwen2} & Screenshot & 1058 & 339 \\
    \rowcolor{OurColor}
    \textbf{\ours (Ours)} & Metadata & 652 & 11 \\
    \rowcolor{OurColor}
    \textbf{\ours (Ours)} & Screenshot & 520 & 11 \\
  \bottomrule
  \end{tabular}
  }
\label{tab:token}
\vspace{-0.1cm}
\end{table}

Table~\ref{tab:supp_cot} presents an analysis of performance enhancement without weight updates through Chain-of-Thought (CoT) prompting. Specifically, we augment input prompts with CoT instructions, enabling the model to decompose the task and reason about subtasks before generating the final solution. This approach incurs the trade-off of increased token generation, thereby reducing inference efficiency and increasing computational cost. Comparing the closed-weight best performance between the two tables, we observe that CoT prompting consistently improves the best observed scores across both ingestion modalities, indicating that at least some closed-weight models benefit meaningfully from explicit reasoning steps. In contrast, both Qwen variants demonstrate stable performance without significant gains. This phenomenon can be attributed to the limited model capacity of these smaller architectures, which constrains their reasoning and planning capabilities necessary for effective CoT utilization.

\begin{table*}[h]
  \centering
  \caption{
  Zero-shot evaluation on test set with Chain-of-Thought (CoT) prompting to enhance reasoning capabilities. Upper section presents metadata-based evaluation; lower section presents screenshot-based evaluation. Closed-weight results are reported as the best (max) performance observed over $n{=}4$ models (Claude Sonnet 3.7~\cite{claude-37}, Nova Lite 2.0~\cite{nova2}, Nova Pro 1.0~\cite{nova1}, Nova Premier 1.0~\cite{novapremier}).
  }
  \setlength{\tabcolsep}{.4em}
  \resizebox{0.88\linewidth}{!}{%
  \begin{tabular}{l ccc ccc}
   \toprule
    & \multicolumn{3}{c}{\textbf{Global Metrics}} & \multicolumn{3}{c}{\textbf{Localization Metrics}} \\
    \cmidrule(lr){2-4} \cmidrule(lr){5-7}
     \textbf{Model} & Precision & Recall & F1-score & Precision & Recall & F1-score \\
    \midrule
    \rowcolor{lightgray}
    \multicolumn{7}{l}{\textit{Zero-shot Evaluated on Metadata}} \\
     Closed-weight baselines ($n{=}4$) & 71.9 & 69.3 & 69.0 & 56.4 & 53.7 & 50.3 \\
     Qwen-3-VL 4B~\cite{bai2025qwen2} & 65.3 & 60.7 & 55.1 & 42.0 & 27.2 & 27.4 \\
     Qwen-3-VL 8B~\cite{bai2025qwen2} & 60.3 & 58.2 & 52.6 & 38.5 & 28.5 & 26.5 \\
    \midrule
    \rowcolor{lightgray}
    \multicolumn{7}{l}{\textit{Zero-shot Evaluated on Screenshot}} \\
     Closed-weight baselines ($n{=}4$) & 60.3 & 60.5 & 60.4 & 38.7 & 40.5 & 36.3 \\
     Qwen-3-VL 4B~\cite{bai2025qwen2} & 64.9 & 63.5 & 63.3 & 38.4 & 44.7 & 40.4 \\
     Qwen-3-VL 8B~\cite{bai2025qwen2} & 58.8 & 59.0 & 57.6 & 36.2 & 35.7 & 33.4 \\
  \bottomrule
  \end{tabular}%
  }%
  \vspace{+0.2cm}
\label{tab:supp_cot}
\vspace{-0.35cm}
\end{table*}

\begin{figure}[h]
\centering
\begin{lstlisting}
(*\ttfamily\bfseries\color{GrayL}<|begin\_of\_text|>*)
(*\bfseries\ttfamily\color{GrayL} <|start\_header\_id|>system<|end\_header\_id|>*)
    You are an expert at detecting inconsistencies in product information at text level, image level and text-image.(*\ttfamily\bfseries\color{GrayL}<|eot\_id|>*)
    
(*\bfseries\ttfamily\color{cornellred}<|start\_header\_id|>user<|end\_header\_id|>*)
    (*\bfseries\ttfamily\color{imagecolor}<image>*)
    
    TASK: Compare the product text with any images shown and determine if there are contradictions and their localization.
    Product Information:
    - Title: {title}
    - Description: {description}
    - Features: {features}
    # Instructions:
    # 1. Look for contradictions between text and images
    # 2. Check for mismatched informations
    # 3. Ignore missing information and fields - only flag actual contradictions
    (*\ttfamily\bfseries\color{GrayL}<|eot\_id|>*)

(*\bfseries\ttfamily\color{coolblack}<|start\_header\_id|>assistant<|end\_header\_id|>*)
    (*\bfseries\ttfamily\color{retcolor}<CONTR>*) <loc>{local_label}</loc>

\end{lstlisting}
\caption{
Training and evaluation prompt template for metadata-based inconsistency detection. The system processes different product fields to identify and localize contradictions to specific field categories.
}
\label{fig:prompt_metadata}
\end{figure}

\begin{figure}[h]
\centering
\begin{lstlisting}
(*\ttfamily\bfseries\color{GrayL}<|begin\_of\_text|>*)
(*\bfseries\ttfamily\color{GrayL} <|start\_header\_id|>system<|end\_header\_id|>*)
    You are an expert at detecting inconsistencies in product information at text level, image level and text-image.(*\ttfamily\bfseries\color{GrayL}<|eot\_id|>*)
    
(*\bfseries\ttfamily\color{cornellred}<|start\_header\_id|>user<|end\_header\_id|>*)
    (*\bfseries\ttfamily\color{imagecolor}<image>*)
    
    TASK: Compare the product text with any images shown and determine if there are contradictions and their localization.
    The product information is shown in the image screenshots.
    # Instructions:
    # 1. Look for contradictions between text and images
    # 2. Check for mismatched informations
    # 3. Ignore missing information and fields - only flag actual contradictions
    (*\ttfamily\bfseries\color{GrayL}<|eot\_id|>*)

(*\bfseries\ttfamily\color{coolblack}<|start\_header\_id|>assistant<|end\_header\_id|>*)
    (*\bfseries\ttfamily\color{retcolor}<CONTR>*) <loc>{local_label}</loc>

\end{lstlisting}
\caption{
Training and evaluation prompt for screenshot-based multimodal inconsistency detection. The system processes high-density product page screenshots to extract visual and textual information, detect contradictions between modalities, and precisely localize inconsistencies to specific field categories.
}
\vspace{-0.4cm}
\label{fig:prompt_screenshot}
\end{figure}
\vspace{-0.4cm}

\clearpage

\end{document}